\documentclass[conference]{IEEEtran}
\IEEEoverridecommandlockouts
\usepackage{cite}
\usepackage{amsmath,amssymb,amsfonts}
\usepackage{algorithmic}
\usepackage{graphicx}
\usepackage{textcomp}
\usepackage{xcolor}
\usepackage{url}
\usepackage{multirow}
\usepackage{tabularx}
\usepackage{booktabs}
\usepackage{siunitx}
\usepackage{float}
\usepackage{subcaption}

\def\BibTeX{{\rm B\kern-.05em{\sc i\kern-.025em b}\kern-.08em
    T\kern-.1667em\lower.7ex\hbox{E}\kern-.125emX}}
\begin{document}

\title{Data-Efficient Forecasting for Compressed Air Systems: Retraining Instead of More Data\thanks{\copyright~2025 IEEE. Personal use of this material is permitted. Permission from IEEE must be obtained for all other uses, in any current or future media, including reprinting/republishing this material for advertising or promotional purposes, creating new collective works, for resale or redistribution to servers or lists, or reuse of any copyrighted component of this work in other works. Accepted version with minor corrections. Published version: DOI 10.1109/CGEE65971.2025.11327906.}}

\author{
\IEEEauthorblockN{Vincent Bezold*}
\IEEEauthorblockA{
\textit{EEP Institute} \\
\textit{University of Stuttgart}\\
Stuttgart, Germany\\
vincent.bezold@ipa.fraunhofer.de\\
0009-0006-4430-4710\\
*corresponding author} 
~\\
\and
\IEEEauthorblockN{Nathanael Weckerlein}
\IEEEauthorblockA{
\textit{EEP Institute} \\
\textit{University of Stuttgart}\\
Stuttgart, Germany\\
0009-0001-2439-1531}
~\\
\and
\IEEEauthorblockN{Felix Schnell}
\IEEEauthorblockA{
\textit{Fraunhofer IPA} \\
\textit{EEP Institute} \\
\textit{University of Stuttgart}\\
Stuttgart, Germany \\
felix.schnell@eep.uni-stuttgart.de
}
~\\
\and
\IEEEauthorblockN{Alexander Sauer}
\IEEEauthorblockA{
\textit{Fraunhofer IPA} \\
Stuttgart, Germany\\
\textit{EEP Institute} \\
\textit{University of Stuttgart}\\
Stuttgart, Germany\\
0000-0003-3822-1514}
}

\maketitle

\begin{abstract}
Compressed air is a widely used but energy-intensive utility in industry, making demand forecasting an important lever for energy efficiency and intelligent system control. In addition to enabling smarter compressor scheduling, short-term forecasts support the integration of compressed air energy storage as a buffer in flexible manufacturing environments.

This study investigates how retraining strategies improve forecast robustness and reduce reliance on large historical datasets. Using two real-world industrial datasets, we benchmark three representative forecasting models: Ridge regression, ExtraTreesRegressor, and LSTM, across different forecast horizons, training data volumes, and retraining frequencies.

Our findings show that retraining is essential for maintaining accuracy even when training data is significantly reduced. Weekly retraining allows complex models to preserve performance despite reductions of up to 90 percent in dataset size, thereby reducing both data and computational demands. This also enables earlier model deployment without long data collection phases. The results provide practical guidance for implementing forecasting systems under industrial constraints and support efficient integration of predictive control in compressed air systems.

\end{abstract}


\section{Introduction}

Compressed air is a key secondary energy carrier used to power industrial machinery and control systems~\cite{Hernandez2020CompressedAir}. Despite its versatility, compressed air is among the most expensive forms of energy due to significant conversion losses and high operational costs. Only 10--30\% of the input electrical energy is typically converted into useful compressed air, making it one of the least efficient and most costly utilities in manufacturing~\cite{DOE2000TipSheet, Hernandez2020CompressedAir}.

Efficient operation of compressed air systems therefore plays a critical role in reducing industrial electricity consumption and emissions. 
Short-term forecasting of compressed air demand enables intelligent control strategies that reduce peak loads, improve compressor scheduling, and support demand-side management~\cite{Shukla2023PeakForecast, paper_DaChun}. Importantly, such forecasting capabilities are also foundational for the integration of compressed air energy storage solutions, which are gaining traction as a flexible, scalable technology for industrial load balancing and grid-interactive operations~\cite{Wang2017CAESoverview}.

However, forecasting compressed air demand in real-world settings presents several challenges: historical data may be limited, operational conditions vary over time, and models require frequent updating to remain accurate~\cite{FatimaRahimi2024ForecastingReview}. These factors make it necessary to evaluate not only the predictive performance of different forecasting models, but also their robustness under practical constraints such as limited training data and varying retraining strategies.

This paper addresses this gap by systematically benchmarking established forecasting methods on two real-world industrial datasets. The study analyzes the performance under short-term prediction horizons and varying data availability, with particular attention to retraining frequency. The results inform the design of forecasting-based control systems and enable robust integration of compressed air into flexible energy systems.

\subsection{Related Work}

Forecasting compressed air demand has attracted growing attention due to its role in optimizing industrial energy use. Prior work has proposed data-driven methods ranging from linear regression to deep learning. Boguhn \cite{bachelor_Boguhn_Lastprognose} investigated neural-network-based industrial electrical load forecasting, while Wu et al.\ \cite{paper_DaChun} demonstrated that LSTM models are well-suited for capturing temporal patterns in compressor electrical load forecasting. Kalimuthu et al.\ \cite{paper_Kalimuthu} improved pneumatic forecasting accuracy by combining LSTM with Variational Mode Decomposition.
More recently, Kasprzyk and Gałuszka \cite{kasprzyk2023demand} found that plant-specific models achieved the best forecasting performance.

Beyond compressed air, similar patterns are observed in broader industrial energy forecasting. Raza and Khosravi \cite{raza2015review} surveyed AI-based load forecasting and highlighted the potential of artificial neural networks. Slowik and Urban \cite{slowik2022lstm} validated the feasibility of LSTM-based forecasting in industrial microgrids, reporting high accuracy even in small-scale deployments.

Retraining refers to the regular updating of forecasting models using newly available data and is increasingly studied as a strategy to maintain accuracy in changing environments. Pla and Jiménez Martínez \cite{pla2023retraining} investigated household load forecasting under COVID-19-induced concept drift and showed that retraining can improve accuracy when consumption patterns change drastically. Zhang et al.\ \cite{zhang2023onenet} proposed an online ensembling framework that continuously adapts to shifting patterns, reducing error in non-stationary time series. These approaches are particularly relevant for industrial systems, where usage profiles evolve with operational schedules or external constraints.

To our knowledge, this is the first study to systematically compare a diverse set of forecasting models for compressed air demand in industrial settings. In addition, while retraining and data scarcity have been addressed in isolation, their combined impact under operational constraints has not yet been explored. Our work fills both gaps by benchmarking multiple models across varying retraining strategies and training data volumes.

\subsection{Scope and Contributions}

This study investigates compressed air forecasting under practical constraints like limited data and retraining. Rather than introducing a novel model architecture, the goal is to evaluate the applicability and robustness of established forecasting methods under varying real-world conditions.

The main contributions of this work are as follows:
\begin{itemize}
    \item We implement a structured model selection process across a diverse set of forecasting methods—including linear, ensemble-based, and deep learning models—to identify high-performing candidates for compressed air demand prediction.
    
    \item We systematically analyze forecasting performance across multiple prediction horizons, showing how different model types behave as the forecast window increases.
    
    \item We investigate the interaction between training data volume and retraining frequency, demonstrating that frequent retraining enables robust forecasts even when training data are heavily reduced. This has relevant implications for industrial deployment with limited data availability.
\end{itemize}

Overall, the study provides both methodological insights and practical recommendations for forecasting industrial time series with constrained data and retraining budgets. The approach and findings are transferable to other domains such as electric load or thermal demand forecasting.

\section{Methodology}
\label{sec:methodology}

To evaluate forecasting performance under varying data conditions, this study follows a structured workflow encompassing data preprocessing, model development, and two primary experimental analyses.

\subsection{Data Preprocessing and Baseline Setup}
We begin by assembling a clean and consistent dataset from industrial compressed air systems. Data cleaning includes outlier removal, gap handling, time synchronization, and normalization. A naive last-value predictor serves as a simple benchmark against which more advanced models are evaluated.

\subsection{Model Development and Optimization}
\label{sec:ModelDev}
We identify suitable forecasting models via a structured multistep procedure. First, a diverse set of algorithms is selected to represent different modeling paradigms, including linear, ensemble-based, and deep learning approaches. Feature configurations include consumption, pressure, and time-based signals. 

Subsequently, the optimal lag length is determined by systematically varying the input window size (lag values 1 to 20) and identifying the configuration that yields the lowest forecast error, measured by the root mean square error (RMSE). This approach ensures that the historical input window provides sufficient temporal context without introducing unnecessary model complexity. An 80/20 train–test split is applied to separate training and evaluation data. Once the input structure is fixed, hyperparameter tuning is performed using a grid search with five-fold cross-validation. After completion of these steps, only the models with the lowest error are retained for use in the experimental evaluation.

\subsection{Experimental Focus: Forecast Horizon, Retraining Frequency, and Training Data Volume}

This study comprises three complementary experimental analyses.

The first experiment evaluates forecasting performance across increasing prediction horizons. This establishes a baseline understanding of how model accuracy evolves over time.

The second experiment investigates the impact of retraining frequency by comparing three retraining strategies: no retraining (static model), weekly retraining, and daily retraining. Retraining is performed by continuously extending the training dataset with all newly available data up to the respective retraining point, ensuring that the model reflects the most recent system behavior. This allows us to assess whether more frequent updates improve forecast accuracy in dynamic industrial environments.

The third experiment examines the effect of training data volume by systematically reducing the size of the training dataset in powers of two (e.g., \( \frac{1}{2}, \frac{1}{4}, \frac{1}{8} \), etc.). This experiment is conducted under two conditions: with retraining and without retraining. By analyzing forecast performance under increasingly constrained data availability, the experiment aims to assess whether regular retraining can mitigate the impact of limited historical data. The specific retraining strategy applied is aligned with the configuration that yielded the most robust results in previous experiments (see Section~\ref{sec:results}).

Together, these experiments provide a structured understanding of how time series forecasting performance for compressed air systems depends on temporal context, model update strategies, and historical data availability.

\section{Experimental Setup and Data}
\label{sec:experimental_setup}

This study is based on two anonymized datasets from separate manufacturing plants. Each dataset contains a time series of compressed air consumption (volume flow), system pressure, and timestamp information, recorded at a frequency of one value per minute and spanning approximately 8.5 months. Table~\ref{tab:dataset-overview} summarizes key characteristics of the datasets.

\begin{table}[h]
\centering
\caption{Overview of key characteristics of the datasets.}
\label{tab:dataset-overview}
\begin{tabular}{lccc}
\toprule
Dataset & Mean Pressure  & Mean Flow & Max Flow  \\
\midrule
1 & \SI{6.67(22)}{bar} & \SI{268(150)}{m^3/min} & \SI{500}{m^3/min} \\
2 & \SI{7.97(19)}{bar} & \SI{144(42)}{m^3/min}  & \SI{250}{m^3/min} \\
\bottomrule
\end{tabular}
\end{table}

\section{Results}
\label{sec:results}
\subsection{Baseline Performance: Naive Forecast}
A naive forecasting model was implemented as a performance baseline using the preprocessed datasets described in Section~\ref{sec:methodology}. This assumes the next value equals the last observed value in the input sequence. As it does not involve any model training or parameter estimation, it is a simple yet informative reference point. In all subsequent evaluations, this naive method establishes a lower bound against which the predictive performance of more advanced models can be assessed.

\subsection{Model Selection and Forecasting Configuration}
\label{sec:model_selection}
Following the optimization and evaluation process (Section~\ref{sec:ModelDev}), three models were retained for further analysis due to their consistently low error across forecast horizons and training data scenarios: Ridge regression, ExtraTreesRegressor, and LSTM. ExtraTrees and LSTM performed similarly. Ridge regression served as a robust linear baseline.

In addition to model-specific hyperparameters, a general forecasting configuration was established based on the structured model selection and tuning process outlined in the methodology. This configuration yielded the lowest overall errors across both datasets (Table~\ref{tab:general-configuration}). It includes a fixed lag window of ten time steps and a weekly retraining interval. Among the evaluated feature combinations, volume flow and system pressure together resulted in the best predictive performance. Adding further input features did not consistently improve accuracy and may increase model complexity without clear benefit. All subsequent experiments were conducted using this configuration to ensure comparability.

The final models selected based on their cross-validated performance and configuration are summarized in Table~\ref{tab:final-models}.

\begin{table}[h]
\centering
\caption{Forecast models with optimized hyperparameters.}
\label{tab:final-models}
\begin{tabularx}{\linewidth}{l X}
\toprule
\textbf{Model} & \textbf{Optimized Hyperparameters} \\
\midrule
Ridge Regression & Regularization strength: $\alpha = 1.0$ \\
ExtraTreesRegressor & Number of trees: 250, Maximum tree depth: 30 \\
LSTM & Hidden units: 140, Activation: ReLU, Optimizer: Nadam, Loss function: Huber, Batch size: 48, Epochs: 100 \\
\bottomrule
\end{tabularx}
\end{table}

\begin{table}[h]
\centering
\caption{Forecasting configuration used in all experiments.}
\label{tab:general-configuration}
\begin{tabularx}{\linewidth}{l X}
\toprule
\textbf{Component} & \textbf{Configuration} \\
\midrule
Retraining Frequency & Weekly \\
Input Features & Volume Flow, System Pressure \\
Forecast Target & Compressed Air Demand (Volume Flow) \\
Evaluation Granularity & Per-minute resolution \\
\bottomrule
\end{tabularx}
\end{table}

\subsection{Experimental Results: Forecast Horizon, Retraining, and Data Volume}

\paragraph{Experiment 1: Forecast Horizon Sensitivity}

\begin{figure*}[h]
    \centering
    \begin{subfigure}[b]{0.48\textwidth}
        \includegraphics[width=\textwidth]{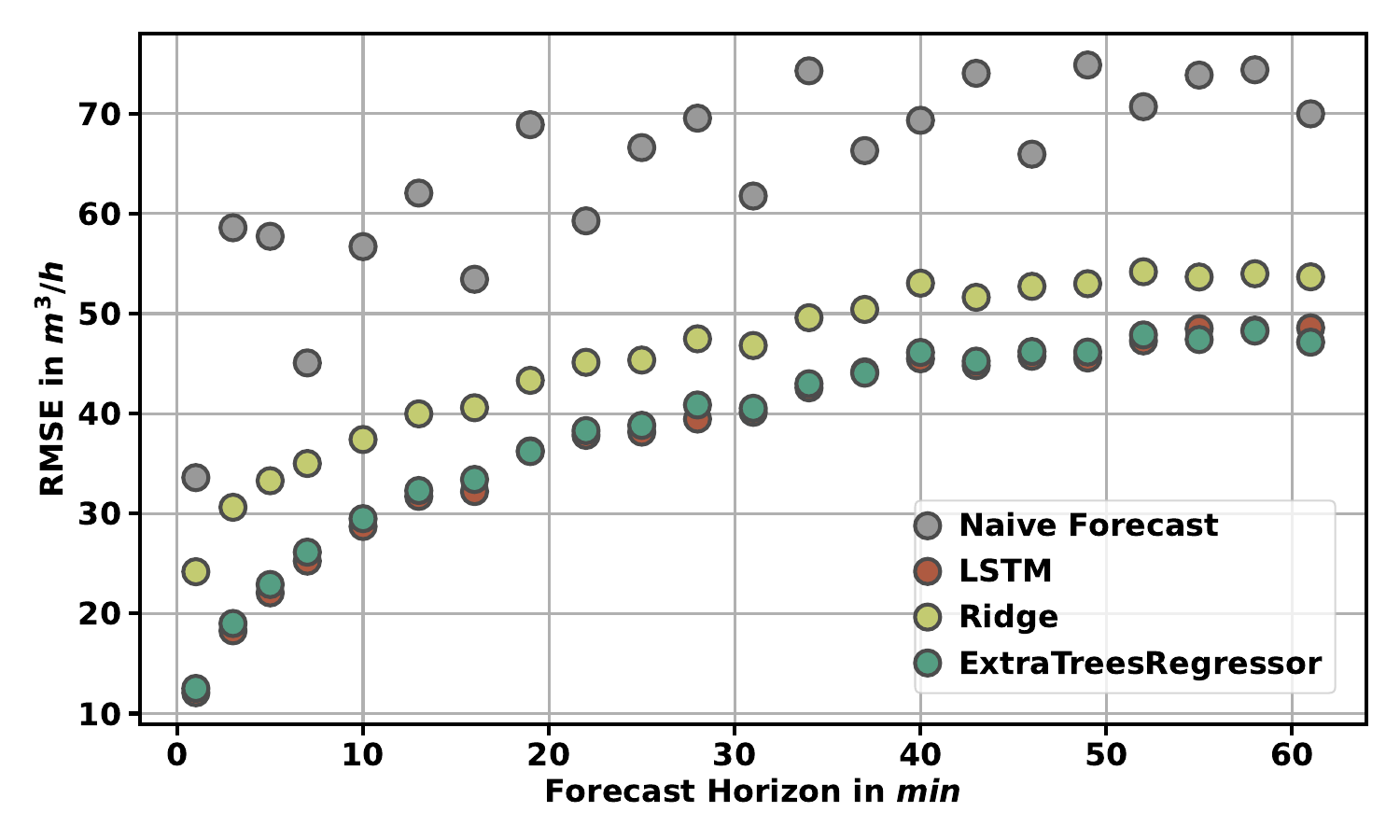}
        \caption{Dataset 1}
        \label{fig:std_horizon-61_2}
    \end{subfigure}
    \hfill
    \begin{subfigure}[b]{0.48\textwidth}
        \includegraphics[width=\textwidth]{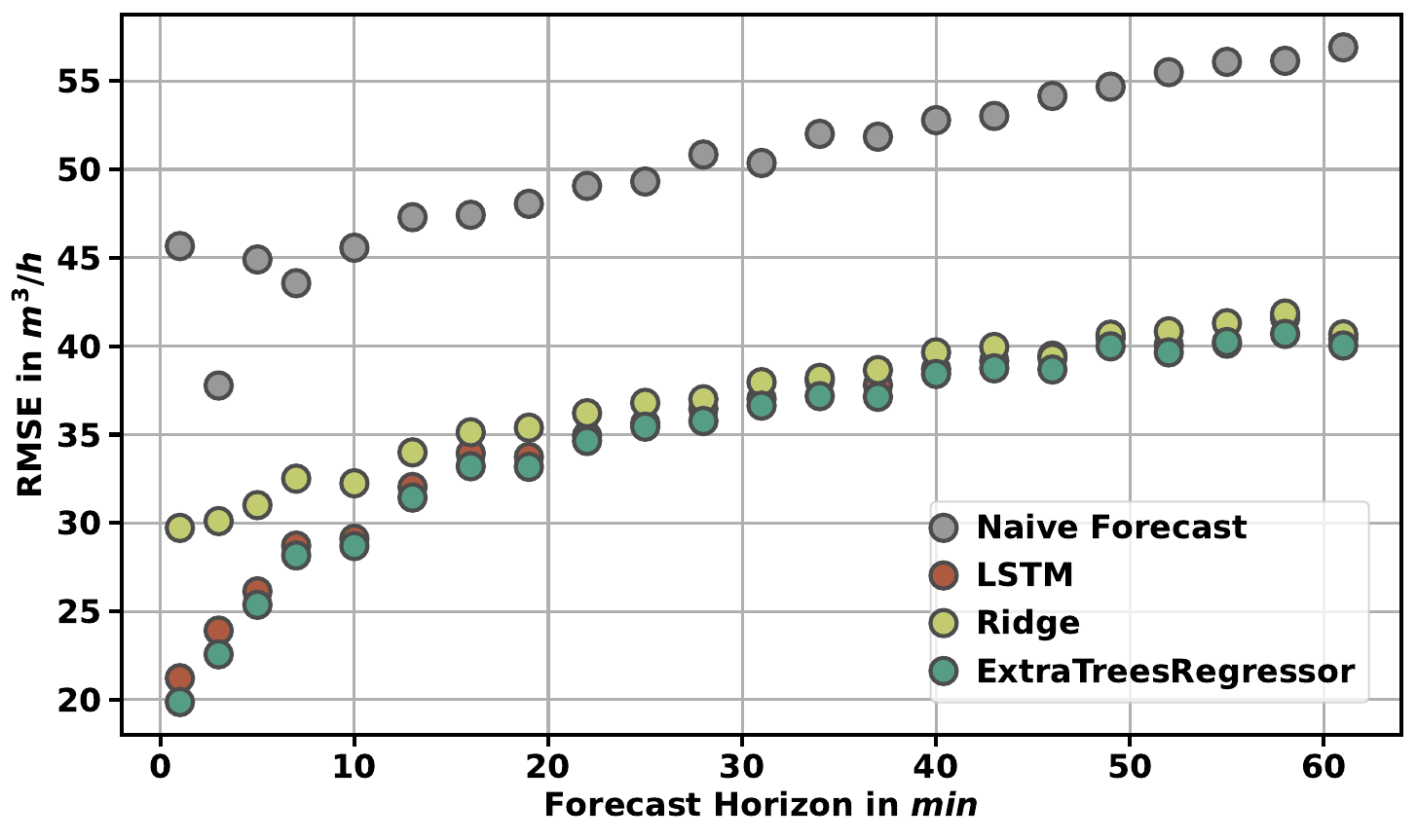}
        \caption{Dataset 2}
        \label{fig:std_horizon-61_3}
    \end{subfigure}
    \caption{Forecasting error (RMSE in $\si{\meter^3\per\hour}$) over increasing forecast horizons.}
    \label{fig:HorTest}
\end{figure*}

To evaluate the forecastability of compressed air demand, all selected models were evaluated over forecast horizons ranging from 1 to 61 minutes. The results for both datasets are shown in Figure~\ref{fig:HorTest}. Across all horizons, the ExtraTreesRegressor and LSTM outperform the naive baseline, indicating successful learning of temporal dependencies.

Notably, performance differences between the advanced models diminish as the forecast horizon increases. While ExtraTreesRegressor and LSTM demonstrate clear superiority in short-term predictions (up to approximately 15 minutes), Ridge regression begins to match their performance beyond this range, particularly in Dataset~2 (Figure~\ref{fig:std_horizon-61_3}), despite its significantly lower computational demands. This observation suggests that lightweight linear models may suffice for longer horizons in certain settings. However, since this pattern was only observed in one dataset, generalization is limited and should be validated on a case-by-case basis.

For the remainder of the analyses, only the ExtraTreesRegressor and Dataset~2 are used for visualization. However, the observed trends were consistent across both datasets and the LSTM model.

\paragraph{Experiment 2: Retraining Frequency Effects}

\begin{figure}[h]
    \centering
    \includegraphics[width=0.48\textwidth]{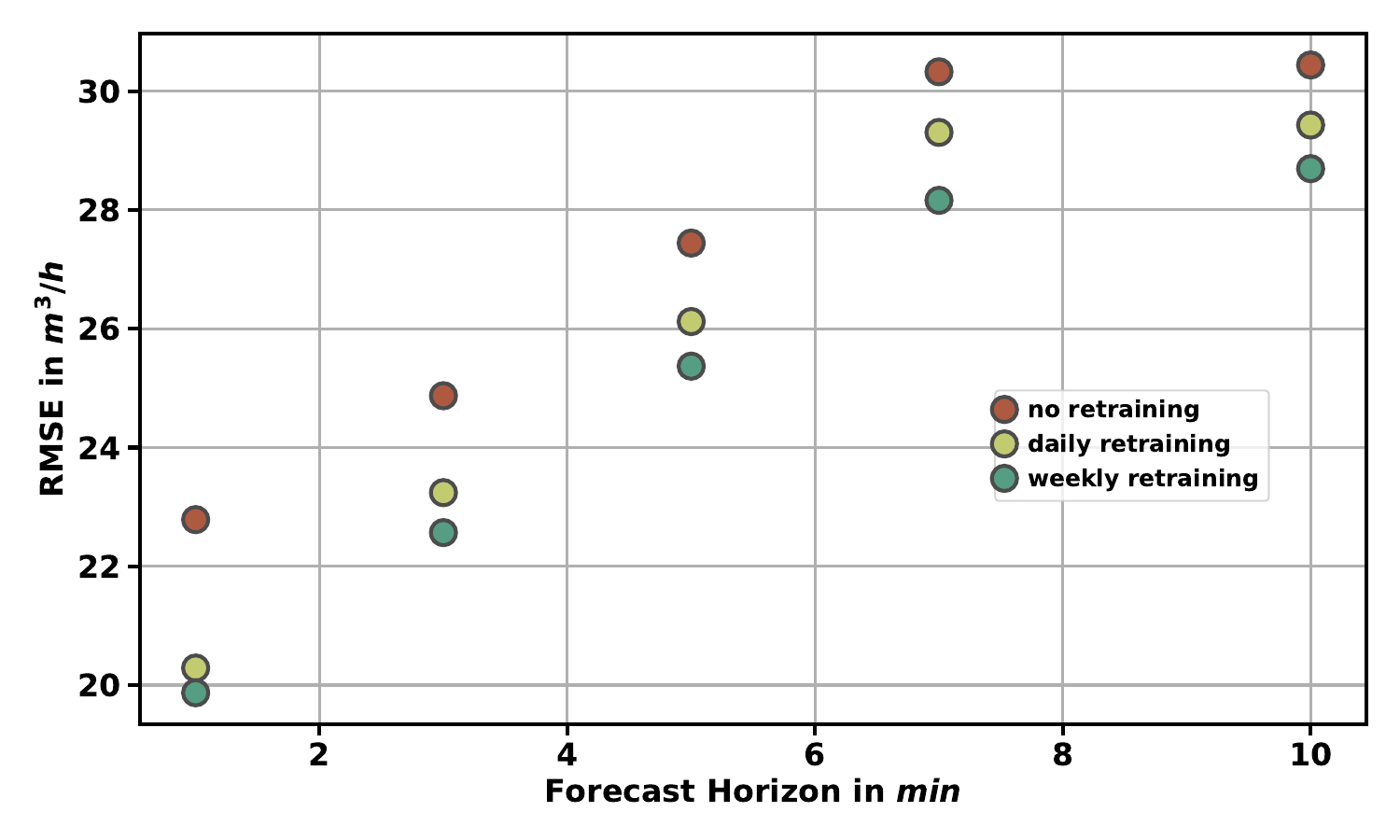}
    \caption{Impact of retraining frequency on forecasting performance for Dataset~2.}
    \label{fig:retraining_3}
\end{figure}

To understand the effect of model retraining, we compared forecasting performance under three retraining schemes: no retraining, weekly retraining, and daily retraining. As shown in Figure~\ref{fig:retraining_3}, weekly retraining consistently reduces forecast error compared to the static baseline. Interestingly, daily retraining does not further improve accuracy and even slightly worsens performance. This suggests that compressed air demand patterns exhibit stronger temporal stability on a weekly scale, and overly frequent updates may introduce unnecessary variability or overfitting.

\paragraph{Experiment 3: Effect of Training Data Volume and Retraining Strategy}

In the final experiment, we analyzed how reducing the amount of available training data affects forecasting performance, both with and without retraining. The original training period (around 7 months of per-minute data) was systematically shortened by powers of two (e.g., \( 1, \frac{1}{2}, \frac{1}{4}, \ldots, \frac{1}{32} \)). In the retraining scenario, this reduced dataset was used for initial model training and then extended weekly with newly observed data. The evaluation was consistently performed on a fixed 1.5-month test period across all configurations to ensure comparability. This setup simulates a realistic deployment in which only limited historical data is available at commissioning.

\begin{figure*}[h]
    \centering
    \begin{subfigure}[b]{0.48\textwidth}
        \includegraphics[width=\textwidth]{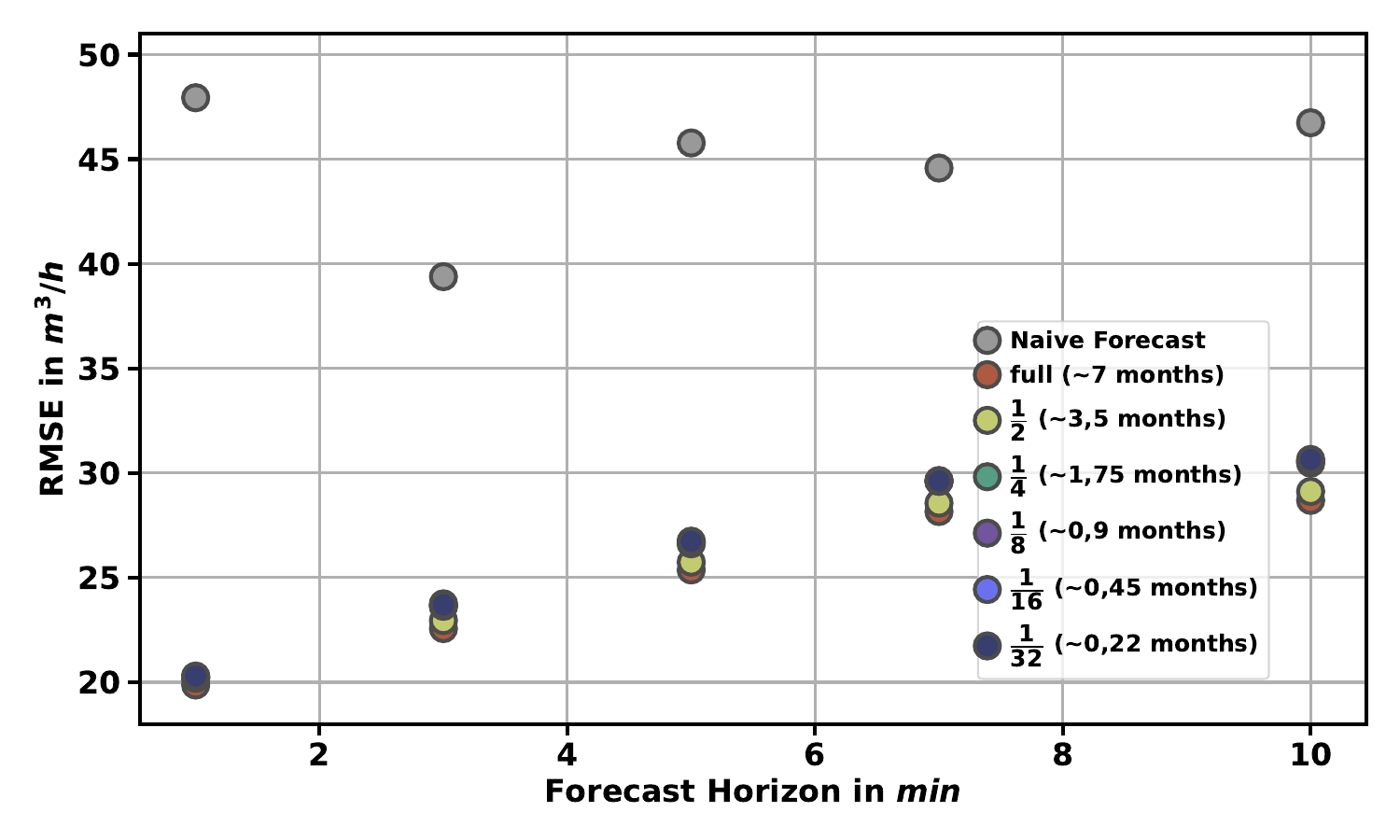}
        \caption{With weekly retraining}
        \label{fig:DataShortingRetrain_3}
    \end{subfigure}
    \hfill
    \begin{subfigure}[b]{0.48\textwidth}
        \includegraphics[width=\textwidth]{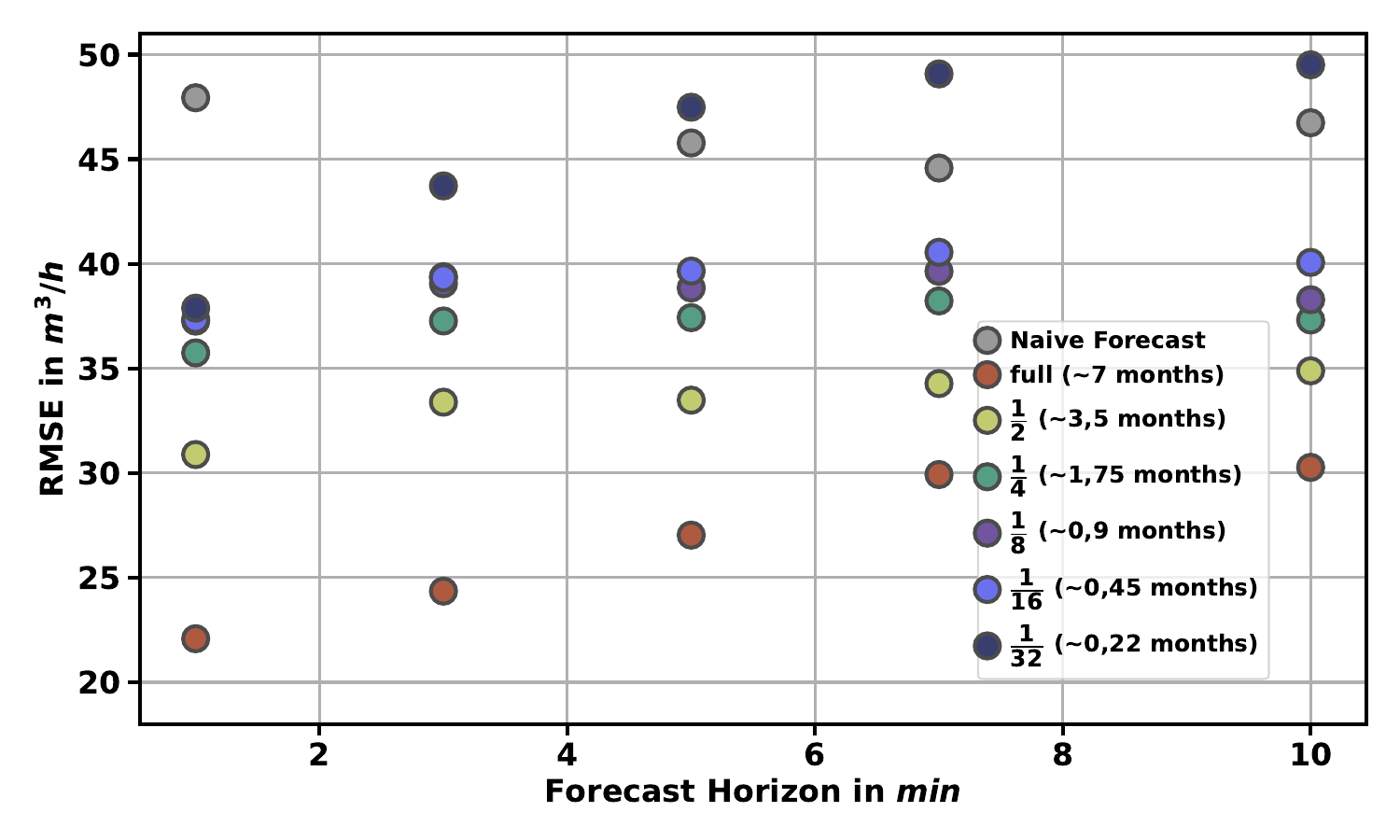}
        \caption{Without retraining}
        \label{fig:DataShortingNoRetrain_3}
    \end{subfigure}
    \caption{Impact of training data volume on forecast quality (RMSE) for different retraining strategies. Dataset~2, forecast horizon: Ten minutes.}
    \label{fig:DataShorting}
\end{figure*}

As shown in Figure~\ref{fig:DataShorting}, weekly retraining largely stabilizes accuracy even under strong data reduction. While performance slightly degrades for extreme reductions (e.g., \( \frac{1}{16} \), \( \frac{1}{32} \)), accuracy remains substantially better than without retraining, where forecast quality deteriorates quickly and eventually converges to the naive baseline. These results highlight that frequent retraining enables robust forecasting with minimal initial data, offering practical benefits in terms of deployment speed and computational efficiency.

\subsection{Discussion}
Overall, the results confirm that data-driven forecasting methods can effectively predict compressed air demand, particularly in short-term horizons where models like ExtraTreesRegressor and LSTM significantly outperform naive baselines. Interestingly, lightweight models such as Ridge regression offer competitive performance at longer horizons, raising questions about the trade-off between model complexity and computational efficiency.

The findings also highlight the central role of retraining: regular model updates mitigate the negative effects of limited training data, enabling robust forecasts even when historical datasets are significantly reduced. This reduces computational burden and eliminates the need for prolonged data collection periods prior to deployment. These observations have practical implications for real-world deployment, suggesting that frequent retraining may be a more resource-efficient and time-saving strategy than accumulating large volumes of training data. Importantly, these trends were observed consistently across datasets, strengthening their relevance beyond isolated case studies.

\section{Limitations and Future Work}
\label{sec:outlook_and_future_work}

While this study provides insights into compressed air demand forecasting under varying data and retraining conditions, several limitations should be noted.

First, the evaluation was based on only two datasets from industrial facilities. Generalization to other plants or configurations requires further investigation.
Second, although multiple forecasting models were compared, the hyperparameter tuning and retraining strategies were optimized only for a selected subset. A more exhaustive analysis across a broader model landscape (e.g., Transformer-based architectures) could offer additional insights.
Third, while frequent retraining offers clear accuracy benefits, it also introduces practical challenges in real-world deployment. Regular model updates require reliable data pipelines, automated retraining infrastructure, and validation procedures to prevent model degradation due to noisy or non-representative data. Retraining frequency must be balanced against cost.

Future work should explore:
\begin{itemize}
    \item Application of the methodology to additional domains, such as forecasting electrical loads or thermal demand.
    \item Integration of probabilistic forecasts to better capture uncertainty, especially at longer horizons.
    \item Assessment of model explainability techniques (e.g., SHAP or feature attribution) to derive operational insights from the models.
    \item Implementation of adaptive retraining pipelines in production environments to validate the observed computational benefits in practice.
\end{itemize}

\section{Conclusion}
\label{sec:conclusion}
This study presents a comprehensive benchmark of forecasting methods for industrial compressed air demand, with a specific emphasis on the effects of training data volume and retraining strategies. Through a structured model selection process, we identified Ridge regression, ExtraTreesRegressor, and LSTM as suitable candidates, each offering distinct trade-offs between accuracy and complexity.

Our experiments demonstrate that complex models deliver superior performance for short-term forecasts, while simpler linear models approach their accuracy at longer horizons. Crucially, the results highlight the importance of retraining: frequent model updates significantly mitigate the impact of reduced training data and enable robust forecasting even with limited historical information. 

Beyond reducing computational effort, retraining also facilitates earlier deployment of forecasting models, as reliable predictions can be achieved with shorter data collection periods. This advantage is particularly relevant in operational contexts where fast integration and return on investment are critical. 

These findings offer practical guidance for deploying data-driven forecasting systems under real-world constraints and suggest that adaptive retraining may be a more effective strategy than accumulating large datasets. The methodology is transferable to related domains and provides a foundation for further research on efficient and explainable forecasting in industrial environments.

\section*{Acknowledgment}
The authors gratefully acknowledge the financial support of the \textit{Kopernikus} project \textit{SynErgie}, funded by the Federal Ministry of Research, Technology and Space (BMFTR). We thank our project partner WRS Energie + Druckluft GmbH for providing the data and process knowledge. ChatGPT was used during manuscript preparation to assist with proofreading and language refinement. All content was subsequently reviewed by the authors, who take full responsibility for its content.

\bibliographystyle{unsrt}
\bibliography{bib_v2}

\end{document}